\documentclass[10pt,twocolumn,letterpaper]{article}

\usepackage[pagenumbers]{cvpr} 

\usepackage{subcaption}
\usepackage{multirow}
\usepackage{xcolor} %
\usepackage{algorithm}
\usepackage{enumitem}  
\usepackage{newfloat}
\usepackage{listings}%

\newcommand{\code}[1]{\ifmmode\text{\ttfamily #1}\else\texttt{#1}\fi}
\usepackage{booktabs}
\usepackage{graphicx}
\usepackage{algorithm}
\usepackage{algorithmic}
\usepackage{amsmath,amssymb,amsfonts}
\usepackage{array}

\usepackage{multirow}
\usepackage{arydshln}
\usepackage{placeins}
\usepackage{cuted}

\newcommand{\method}{MemoryRoPE\xspace}

\definecolor{cvprblue}{rgb}{0.21,0.49,0.74}
\usepackage[pagebackref,breaklinks,colorlinks,allcolors=cvprblue]{hyperref}

\def\confName{CVPR}
\def\confYear{2027}

\title{MemoryRoPE: Camera-Ray Rotary Position Embedding with Memory for View-Consistent Video Generation}

\author{
Yangyang Xu \quad
Chendong Xiang \quad
Xi Ye \quad
Jun Zhu\thanks{Corresponding author.}\\[3pt]
{ Department of Computer Science and Technology,}
{ Tsinghua University}
}

\begin{document}
\maketitle
\begin{abstract}
Recent advances in camera-controlled video generation enable synthesis along prescribed camera trajectories. However, adherence to camera motion does not ensure scene consistency: previously observed regions may change in appearance when revisited. We hypothesize that implicit history reuse contributes to this limitation, since geometric encoding establishes cross-view compatibility without explicitly determining how historical appearance should inform current-frame denoising. To address this gap, we propose ray-aware history re-attention, which retrieves clean historical features for noisy-frame queries using fixed-depth camera-ray rotary encoding. A bounded causal set combines an initial anchor with recent frames, providing long-range appearance references and short-range temporal context. This independently normalized history read makes appearance evidence directly available to the denoising process without requiring explicit pixel correspondences. We instantiate the mechanism as \method{} within causal video flow-matching models, introducing noisy-branch residual updates during teacher-forced training while preserving the backbone self-attention pathway. On ViewBench, \method{} improves reconstruction and loop-closure metrics for $30^\circ$ and $75^\circ$ excursions, with budget-matched ablations supporting the anchor-and-recent design. These gains are achieved with historical retrieval disabled during autoregressive sampling. Matched RealEstate10K comparisons show modest PSNR/SSIM gains over the no-memory baseline but higher FVD and camera trajectory errors.
Project page: \url{https://yangyangxu0.github.io/MemoryRoPE}.
\end{abstract}    

\section{Introduction}
\label{sec:Introduction}

Camera-controlled video generation should synthesize a scene along a prescribed camera trajectory while preserving its appearance and structure across viewpoints. A stringent test of this capability is loop closure: when the camera returns to a previously observed viewpoint, the generated frame should recover the earlier identity, color, texture, and layout rather than produce a newly plausible but inconsistent version of the same region. This requirement is not equivalent to camera-pose accuracy. A sequence may follow the requested trajectory while progressively rewriting scene content, preventing it from maintaining visual consistency under substantial camera motion.

Despite progress, long-horizon camera-controlled video generation still faces a fundamental gap between geometric correspondence and access to previously observed appearance. Spatiotemporal RoPE encodes video-grid offsets, while camera-relative methods such as GTA, PRoPE, and ReRoPE incorporate viewpoint geometry without specifying which historical observation should be recalled~\citep{iclr2024gta,li2026cameraRoPE,li2026rerope}. RayRoPE adds predicted depth and uncertainty to model scene-adaptive ray relationships, but does not define historical retrieval for causal video generation~\citep{wu2026rayrope}. ViewRope does retrieve relevant past frames through ray-aware sparse attention; however, its geometric encoding uses viewing direction without explicitly representing camera-center translation or scene depth~\citep{xiang2026viewrope}.
Consequently, relating two views geometrically does not guarantee that the appearance evidence needed to reconstruct a revisited scene region reaches the current noisy token. 
Building on existing geometric encodings and causal access to past frames, we study how selected historical observations should contribute to denoising. In our teacher-forced causal backbone, noisy-frame queries already attend to clean preceding frames.
These tokens share a softmax with current noisy-frame tokens and other visible context.

In this work, we introduce \method{}, a ray-aware history re-attention module for causal video flow-matching models. Building on spatiotemporal RoPE and Full RayRoPE, each noisy-frame query additionally attends to clean keys and values from a bounded causal set comprising the initial anchor and recent frames. The anchor supplies a long-range appearance reference, while recent frames provide local temporal context; cross-view associations emerge through attention without explicit pixel correspondences. The retrieved feature is added only to the noisy-frame attention output, preserving the backbone’s original self-attention pathway. In our primary setting, this branch operates during teacher-forced training and is disabled during autoregressive sampling. We therefore characterize \method{} as a training-time history-reuse mechanism, and study inference-time retrieval separately.

By explicitly revisiting clean history during training, \method{} helps the model preserve appearance cues beyond the recent temporal window while remaining responsive to local changes. This capability is particularly useful for autoregressive camera-controlled video generation, where previously observed content may re-enter view after substantial camera motion. 
We evaluate MemoryRoPE on ViewBench under camera excursions of $30^{\circ}$ and $75^{\circ}$, with 140 test samples per angle. We measure reconstruction quality using PSNR, SSIM, and LPIPS, and assess endpoint appearance consistency using LPIPS between the generated final frame and the ground-truth initial frame. Averaged across both angles, MemoryRoPE improves PSNR from 16.780 to 17.190 dB and SSIM from 0.4297 to 0.4482, while reducing LPIPS from 0.4649 to 0.4562 and endpoint LPIPS from 0.4537 to 0.4443 compared with a matched no-memory baseline. Notably, these improvements are achieved with auxiliary memory retrieval disabled during autoregressive inference, demonstrating the effectiveness of explicit history reuse during training.
On RealEstate10K, MemoryRoPE slightly improves PSNR and SSIM over the no-memory baseline but increases FVD and camera trajectory errors.

The main contributions are as follows:
\begin{itemize}
  \item We introduce \method{}, a ray-aware clean-history retrieval formulation that makes historical appearance aggregation explicit in teacher-forced causal video flow matching.
  \item We develop a bounded anchor-and-recent memory design with independently normalized causal retrieval and residual updates to noisy-frame representations.
  \item We demonstrate that training with \method{} improves mean reconstruction and loop-closure metrics on ViewBench. Controlled comparisons across three training seeds establish the overall gains, while budget-matched ablations support the value of retaining an anchor alongside recent history.
\end{itemize}

\section{Related Work}
\label{sec:related_work}

\textbf{Camera-Relative and Ray-Aware Geometry Encoding.}
Multi-view transformers increasingly incorporate camera geometry into attention rather than relying only on absolute pose or image-grid coordinates.
EscherNet introduces Cameras Positional Encoding (CaPE), which conditions cross-view attention on relative camera transformations~\citep{kong2024eschernet}.
GTA generalizes geometry-aware attention by representing the relation between query and key--value frames as a relative group transformation~\citep{iclr2024gta}.
PRoPE further treats the complete camera frustum, including intrinsics and extrinsics, as a relative positional encoding~\citep{li2026cameraRoPE}.
In parallel, geometric extensions of RoPE~\citep{su2024roformer} adapt pretrained attention to camera and ray structures.
ReRoPE injects relative camera information into under-utilized low-frequency temporal RoPE bands while preserving the remaining pretrained positional structure~\citep{li2026rerope}.
ViewRope rotates a query/key subspace using world-aligned viewing-ray directions~\citep{xiang2026viewrope}, whereas RayRoPE introduces scene-adaptive projective ray encoding using a predicted along-ray location and uncertainty~\citep{wu2026rayrope}.
SCoPE introduces additive Pl\"ucker ray features into attention queries and keys while preserving the pretrained spatiotemporal RoPE~\citep{yin2026raype}.
These methods mainly improve how tokens from different views are geometrically parameterized and compared.
\method{} builds on this work, using the ray-aware feature space as an address space for historical retrieval rather than proposing another standalone camera encoding.

\paragraph{Camera-Controlled Video Generation.}
Beyond representing camera geometry~\citep{lin2025depthanything3,wang2025vggt,wang2025continuous3d}, recent video generation methods explore explicit control over camera motion and viewpoint changes.
CameraCtrl introduces camera trajectory conditioning for text-to-video generation, enabling controllable viewpoint movement through camera-aware representations~\citep{he2024cameractrl}.
MotionCtrl disentangles camera and object motion for flexible control~\citep{wang2024motionctrl}.
Direct-a-Video enables customized video generation with user-directed camera and object motion~\citep{yang2024direct}.
Recent work extends camera control toward synchronized multi-camera generation, camera-controlled generative rendering, 3D-informed world-consistent synthesis~\citep{huang2025voyager}, dynamic scene exploration, and consistent multi-video generation~
\citep{bai2025recammaster,bai2024syncammaster,ren2025gen3c,he2025cameractrl,kuang2024collaborative}.
Other approaches focus more directly on 3D camera control and trajectory manipulation in video diffusion models, including VD3D~\citep{bahmani2024vd3d}, AC3D~\citep{bahmani2025ac3d}, TrajectoryCrafter~\citep{yu2025trajectorycrafter}, and Latent-Reframe~\citep{zhou2025latent}.
Meanwhile, foundational and large-scale video diffusion models such as Video Diffusion Models, Make-A-Video, Imagen Video, and Stable Video Diffusion demonstrate the scalability of diffusion-based video synthesis~\citep{ho2022videodiffusion,singer2022makeavideo,ho2022imagenvideo,blattmann2023stablevideo}.
These approaches establish camera conditioning and geometry-based scene reuse as effective mechanisms for controlled generation. Our work focuses on the aggregation of historical features within the denoising attention computation.

\paragraph{Historical Context and Spatial Memory for Video Generation.}
Memory-augmented video generation addresses the loss of scene information
beyond the temporal context window~\citep{lian2025towardMemoryWM,sun2025worldplay}.
Frame-based approaches retain historical observations and access them through
camera-overlap retrieval or state-aware memory
attention~\citep{yu2025contextasmemory,xiao2025worldmem,gao2026memcam}.
Geometry-based approaches further organize history using surfel-indexed views~\citep{Li2025VMem}, point-cloud memory complemented by episodic keyframes~\citep{wu2025longtermspatialmemory}, or point-to-frame retrieval~\citep{huang2025memoryforcing} from reconstructed geometry~\citep{ling2024dl3dv,liu2025plana3r,wang2025moge2,xu2025geometrycrafter}.
ViewRope instead estimates historical relevance in a ray-aware attention space and selects frames through geometry-aware sparse attention~\citep{xiang2026viewrope}. A complementary direction improves memory capacity under limited context budgets. WorldPack combines trajectory packing with memory retrieval~\citep{oshima2025worldpack}, while Ring Forcing couples distant-history training with history compression and sparse RoPE~\citep{xue2026ringforcing}.
MemRoPE aggregates evicted key-value states into evolving memory tokens and applies RoPE online, enabling training-free generation with a fixed cache~\citep{kim2026memrope}.
WorldCrafter learns an implicit 3D-aware memory whose pose-conditioned readout produces a fixed set of target-view tokens~\citep{yu2026worldcrafter}.
These studies establish complementary strategies for selecting, representing, and compressing historical evidence.
Our focus is the organization of historical access during teacher-forced flow matching: noisy-frame queries densely attend to clean anchor and recent-frame features from a configured causal set in a shared ray-aligned space. 


\section{Methods}
\label{sec:method}

\subsection{Preliminaries}
\textbf{Two-Dimensional Rotary Positional Encoding.}
Given an image token at spatial coordinate $(h,w)$, 2D RoPE assigns independent rotations to its vertical and horizontal positions. For each axis $a\in\{h,w\}$, RoPE~\citep{su2024roformer} rotates channel pair $m=0,\ldots,d_a/2-1$ as
\begin{equation}
\begin{aligned}
\widetilde{z}_{2m}
&=z_{2m}\cos\theta_m^{(a)}
-z_{2m+1}\sin\theta_m^{(a)},\\
\widetilde{z}_{2m+1}
&=z_{2m}\sin\theta_m^{(a)}
+z_{2m+1}\cos\theta_m^{(a)},\\
\theta_m^{(a)}
&=p_a\,10000^{-2m/d_a},
\end{aligned}
\end{equation}
where $p_a\in\{h,w\}$ and $d_a$ is the feature dimension allocated to axis
$a$. The factorized 2D transformation is
\begin{equation}
\begin{aligned}
\mathbf{R}_{\mathrm{2D}}(h,w)
&=\mathbf{R}_{h}(h)\oplus\mathbf{R}_{w}(w),\\
\widetilde{\mathbf{z}}_{h,w}
&=\mathbf{R}_{\mathrm{2D}}(h,w)\mathbf{z}_{h,w}.
\end{aligned}
\end{equation}
Applied to queries and keys, the resulting dot product depends on relative image-plane displacement. However, 2D RoPE does not encode temporal position, camera motion, or 3D scene geometry.

\paragraph{Ray-Aware Positional Encoding.}
RayRoPE~\citep{wu2026rayrope} represents each patch by a finite 3D ray segment.
Let $\Pi_t=[\mathbf{R}_t\mid\mathbf{c}_t]$ be the camera-to-world pose, $\mathbf{K}_t$ the intrinsics, and $\bar{\mathbf{u}}$ the homogeneous coordinate of patch $u$. A depth head predicts $(\mu_{t,u},\sigma_{t,u})$, from which
\begin{equation}
\begin{aligned}
\mathbf{r}_{t,u}
&=\mathbf{R}_t\mathbf{K}_t^{-1}\bar{\mathbf{u}}, \quad
d_{t,u}^{\pm}
=\exp(\mu_{t,u}\pm\sigma_{t,u}),\\
\mathbf{p}_{t,u}^{\pm}
&=\mathbf{c}_t+d_{t,u}^{\pm}\mathbf{r}_{t,u}.
\end{aligned}
\end{equation}
For query view $i$, the camera center and segment endpoints are expressed in the query-camera frame to obtain the relative geometric coordinate $\mathbf{g}_{t,u}^{(i)}$. The corresponding ray-aware encoding is
\begin{equation}
\begin{aligned}
\mathbf{g}_{t,u}^{(i)}
=\mathcal{G}_{i}
  (\mathbf{c}_t,\mathbf{p}_{t,u}^{-},
   \mathbf{p}_{t,u}^{+}), \quad
\widetilde{\mathbf{z}}_{t,u}^{(i)}
=\Phi(\mathbf{g}_{t,u}^{(i)})
  \mathbf{z}_{t,u},
\end{aligned}
\end{equation}
where $\Phi$ averages the rotary coefficients between the two endpoint phases, thereby encoding relative camera pose, intrinsics, and predicted depth.

\begin{figure*}[!t]
\centering
\includegraphics[width=0.99\textwidth]{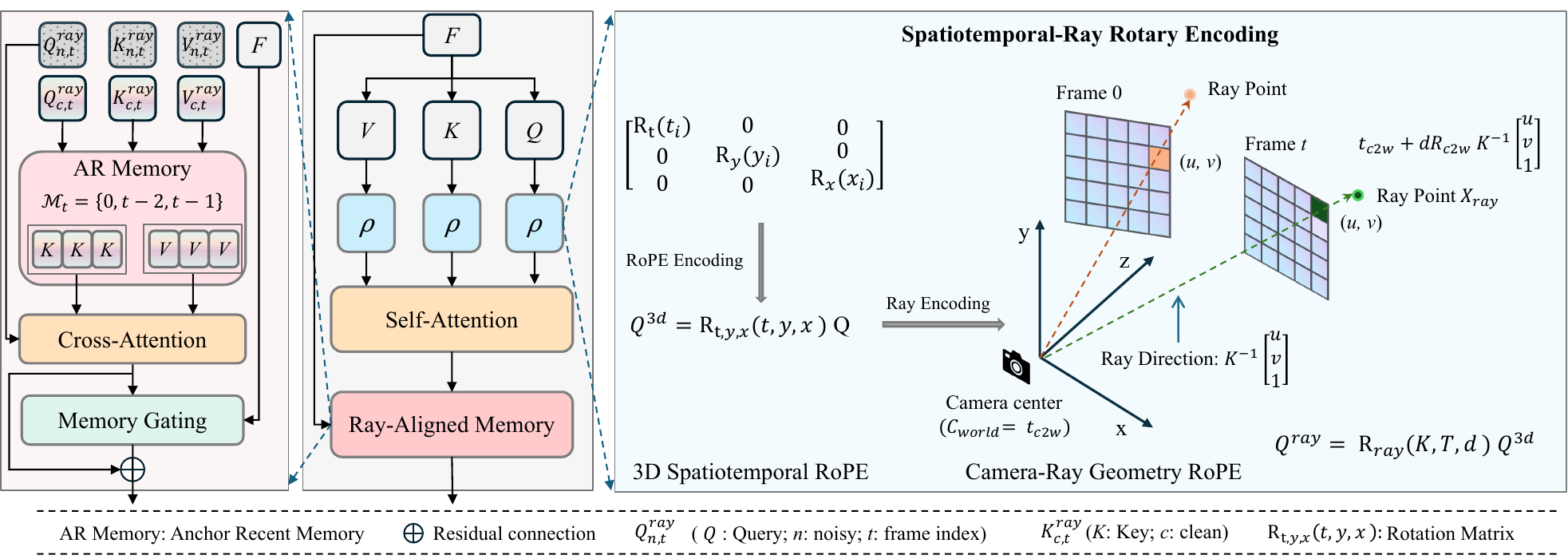}
\caption{
Spatiotemporal-Ray Rotary Encoding sequentially applies spatiotemporal RoPE and camera-ray geometry RoPE. The resulting query, key, and value features enter masked self-attention, after which Ray-Aligned Memory retrieves clean historical features and injects them into the noisy branch through a scaled residual connection.
}
\label{fig:rayrope}
\end{figure*}

\paragraph{Teacher-Forced Flow Matching.}
We build our method on a causal video diffusion transformer trained with teacher-forced flow matching. 
The key observation is that the clean historical frames available during teacher forcing contain reliable appearance and geometry cues, but the backbone's causal attention does not explicitly separate them as a structured memory source for denoising future noisy frames. Inspired by recent ray-based positional encodings for multi-view attention~\citep{wu2026rayrope}, we introduce \textbf{\method{}}, a lightweight geometry-aware memory residual that allows noisy-frame queries to retrieve information from past clean-frame keys and values in a ray-aligned attention space.

Let $I$ denote a ground-truth video and let
\begin{equation}
    Z_0 = \mathrm{VAEEnc}(I)
    \in \mathbb{R}^{B \times C_z \times T \times H_z \times W_z}
\end{equation}
be its latent representation. For each video $b$, we uniformly sample an index from the training schedule and obtain the corresponding diffusion timestep $s_b$ and noise level $\sigma_b$. The noise level is shared across all latent frames within that video. Let $\sigma$ denote these per-video levels broadcast over the latent dimensions. With independent standard Gaussian noise $\epsilon$ of the same shape as $Z_0$, the noisy latent is
\begin{equation}
    Z_{\sigma} = (1-\sigma) Z_0 + \sigma \epsilon .
\end{equation}
The transformer input is formed by concatenating the clean and noisy latents along the latent-time dimension:
\begin{equation}
    Z_{\mathrm{in}}
    =
    \mathrm{concat}_{t}\left[ Z_0, Z_{\sigma} \right]
    \in
    \mathbb{R}^{B \times C_z \times 2T \times H_z \times W_z}.
\end{equation}
After patch embedding, the input becomes a token sequence
\begin{equation}
    X \in \mathbb{R}^{B \times 2TN \times D},
    \qquad
    N = H_p W_p ,
\end{equation}
where $N$ is the number of spatial tokens per latent frame. Since the sequence is ordered as clean tokens followed by noisy tokens, the query, key, and value features in each attention layer can be split as
\begin{equation}
\begin{split}
    Q = [Q_c, Q_n], 
    K = [K_c, K_n], 
    V = [V_c, V_n],
\end{split}
\end{equation}
where $c$ denotes the clean teacher-forcing branch and $n$ denotes the noisy denoising branch.
Clean tokens use timestep zero, while noisy tokens share one sampled timestep per video, forming $\boldsymbol{s}_{\mathrm{in}}\in\mathbb{R}^{B\times 2TN}$.
These diffusion timesteps differ from the frame indices used by spatiotemporal RoPE.

For latent-frame index $f\in\{0,\ldots,T-1\}$, let $c_f$ and $n_f$ denote the clean and noisy token blocks, respectively. At every attention layer, their visible key--value blocks are restricted to
\begin{equation}
\begin{aligned}
    \mathcal{V}(c_f) &= \{c_j\mid 0\le j\le f\},\\
    \mathcal{V}(n_f) &= \{c_j\mid 0\le j<f\}\cup\{n_f\}.
\end{aligned}
\label{eq:tf_visibility}
\end{equation}
Each permitted block contains all spatial tokens of the corresponding frame.
The clean branch cannot attend to noisy or future clean frames, and a noisy query cannot attend to its current or future clean counterpart. These layerwise constraints prevent future-frame information from propagating through the clean attention branch.
The flow-matching loss is evaluated only on the noisy branch:
\begin{equation}
    \mathcal{L}_{\mathrm{FM}}
    =
    \left\|
    M \odot
    \left(
    f_{\theta}(Z_{\mathrm{in}}, \sigma, c)
    -
    Y
    \right)
    \right\|_2^2 ,
\end{equation}
where $M$ masks out the clean half of the sequence. Thus, clean frames provide causal context, while the denoising supervision is imposed on noisy frames.

\subsection{\method{} Architecture}
Our objective is to generate camera-controlled videos that preserve scene appearance across viewpoint changes and camera revisits. An overview of \method{} is presented in Figure~\ref{fig:rayrope}. \method{} combines ray-aware matching with clean anchor and recent-frame features to provide historical appearance evidence for noisy-frame denoising during teacher-forced training.

\paragraph{Spatiotemporal-Ray Rotary Encoding.}
Spatiotemporal-Ray Rotary Encoding is performed in two consecutive stages.
First, we extend the 2D spatial rotation to the latent video grid by introducing an independent temporal rotation:
\begin{equation}
\begin{aligned}
\mathbf R_{\mathrm{ST}}(\tau,h,w)
&=\mathbf R_{\tau}(\tau)\oplus\mathbf R_{\mathrm{2D}}(h,w), \quad \\
Q_b^{\mathrm{ST}}
&=\mathbf R_{\mathrm{ST}}Q_b,\quad
K_b^{\mathrm{ST}}=\mathbf R_{\mathrm{ST}}K_b,
\end{aligned}
\label{eq:st_rope}
\end{equation}
where $b\in\{c,n\}$ indexes the clean and noisy branches. 
This stage encodes relative temporal and image-grid offsets while preserving the pretrained spatiotemporal attention structure.

Second, we apply \emph{Camera-Ray Geometry RoPE} (CRG-RoPE), our mask-compatible adaptation of ray geometry encoding to a causal video transformer. RayRoPE~\citep{wu2026rayrope} uses query-camera-dependent key and value rotations inside a dedicated multi-view attention operator. In contrast, CRG-RoPE preserves the original masked self-attention by applying one token-wise ray transform to a selected channel subspace of each clean/noisy branch.

For a token at frame $t$ and image-plane coordinate $(u,v)$, let $\bar{\mathbf u}=[u,v,1]^\top$. Its unnormalized ray direction in the camera coordinate system and the corresponding world-space direction are
\begin{equation}
\begin{aligned}
\mathbf r_{t,u}^{\mathrm{cam}} =\mathbf K_t^{-1}\bar{\mathbf u}, \quad
\mathbf r_{t,u}^{\mathrm{world}}=\mathbf R_{t}^{\mathrm{c2w}}\mathbf r_{t,u}^{\mathrm{cam}},
\end{aligned}
\label{eq:camera_ray_direction}
\end{equation}
where $\mathbf R_t^{\mathrm{c2w}}$ and $\mathbf t_t^{\mathrm{c2w}}$ denote the rotation and translation of the camera-to-world pose. Unlike RayRoPE, which predicts a token-wise depth interval, our current implementation uses a fixed depth $d_0$; the 3D point associated with the ray is therefore
\begin{equation}
\mathbf p_{t,u}(d_0)
=
\mathbf t_t^{\mathrm{c2w}}
+d_0\mathbf R_t^{\mathrm{c2w}}\mathbf K_t^{-1}\bar{\mathbf u}.
\label{eq:fixed_depth_ray_point}
\end{equation}
We set $d_0=1$ in normalized camera coordinates. For multiple sub-rays within a patch, Eq.~\ref{eq:fixed_depth_ray_point} is evaluated at each sampled image-plane location. The camera center and resulting fixed-depth points form a per-token geometric coordinate $\mathbf g_{t,u}$, which is mapped to multi-frequency sinusoidal phases and used to rotate paired feature channels.

Denoting Camera-Ray Geometry RoPE at layer $\ell$ by $\mathcal R_{\mathrm{CRG}}^\ell$, we apply these geometric rotations after spatiotemporal RoPE:
\begin{equation}
(\widetilde Q_b,\widetilde K_b,\widetilde V_b,
\phi_{\ell,b}^{-1})\\
=\mathcal R_{\mathrm{CRG}}^\ell
\left(
Q_b^{\mathrm{ST}},K_b^{\mathrm{ST}},V_b;
{\mathbf g_{t,u}}
\right).
\label{eq:st_ray_rope}
\end{equation}
Unlike the query-dependent key/value transforms in RayRoPE, CRG-RoPE uses the same per-token geometric coefficients for $Q_b$, $K_b$, and, when enabled, $V_b$. 
The paired inverse transform $\phi_{\ell,b}^{-1}$ maps the fused attention output back to the pretrained feature basis. Together, the forward geometric rotations and the inverse output transform preserve the original attention mask and leave the self-attention operator unchanged. More importantly, the resulting ray-aligned features serve not only the base self-attention but also the subsequent Ray-Aligned Memory, providing a shared geometric address space between noisy queries and clean historical keys and values.

Finally, we concatenate the branch-wise features, $\widetilde Q=[\widetilde Q_c;\widetilde Q_n]$ and analogously for $\widetilde K$ and $\widetilde V$, and feed them into the original masked self-attention:
\begin{equation}
    O_{\mathrm{full}}
    =
    \mathrm{Attn}_{\mathrm{mask}}
    (\widetilde Q,\widetilde K,\widetilde V).
\end{equation}
Here, $\mathrm{Attn}_{\mathrm{mask}}$ enforces the frame-level visibility constraints in Eq.~\ref{eq:tf_visibility} for every attention head.

\paragraph{Ray-Aligned Memory.}
Ray-Aligned Memory provides the noisy branch with explicit access to clean historical observations. For each noisy latent frame $f$, we construct a compact causal memory from a set of anchor frames $\mathcal A$ and the $r$ most recent clean frames:
\begin{equation}
    \mathcal{M}(f)
    =
    \left\{ a \in \mathcal{A} \mid a < f \right\}
    \cup
    \left\{
    \max(0,f-r), \ldots, f-1
    \right\},
\end{equation}
where every selected index is strictly smaller than $f$. This combines a stable long-range reference with short-range temporal continuity while preventing access to the current or future clean frames. We gather and flatten the ray-aligned clean keys and values from $\mathcal M(f)$ into $K_{\mathcal M(f)}$ and $V_{\mathcal M(f)}$. Ray-Aligned Memory then performs token-level retrieval using the ray-aligned noisy query $Q_f=\widetilde Q_n^{\mathrm{frm}}[:,f]$:
\begin{equation}
    O_{\mathrm{mem},f}
    =
    \mathrm{softmax}
    \left(
    \frac{
    Q_f K_{\mathcal{M}(f)}^{\top}
    }{\sqrt{d_h}}
    \right)
    V_{\mathcal{M}(f)} .
\end{equation}
The retrieved features are concatenated along the temporal
dimension to form $O_{\mathrm{mem}}$, yielding a sequence of
frame-wise memory representations. If $\mathcal M(f)$ is empty,
the memory output for frame $f$ is set to zero, ensuring a
well-defined output even when no memory entries are retrieved:
\begin{equation}
    O_{\mathrm{mem}}
    =
    \mathrm{concat}_{f=1}^{T}
    \left[
    O_{\mathrm{mem},f}
    \right]
    \in
    \mathbb{R}^{B \times TN \times H_a \times d_h}.
\end{equation}

We split the masked self-attention output into clean and noisy halves:
\begin{equation}
    O_{\mathrm{full}}
    =
    [O_c, O_n].
\label{eq:masked_attention_split}
\end{equation}

\paragraph{Memory Gating.}
Clean memory can be unreliable under occlusion, large viewpoint changes, or imperfect ray geometry. We therefore predict a token-wise memory gate from the noisy-branch feature:
\begin{equation}
    \alpha_{\mathrm{mem}}
    =
    \operatorname{sigmoid}
    \left(
    \operatorname{MLP}_{\mathrm{gate}}(X_n)
    \right),\\
    \alpha_{\mathrm{mem}}
    \in (0,1)^{B \times TN \times 1}.
\label{eq:memory_gate}
\end{equation}
where $X_n\in\mathbb{R}^{B\times TN\times D}$ denotes the noisy-branch token features.
The token-wise gating network comprises LayerNorm and two linear layers with SiLU activation. A sigmoid maps its scalar output to
$\alpha_{\mathrm{mem}}\in(0,1)$.
Only the noisy branch receives the gated memory residual:
\begin{equation}
    O_n^{\prime}
    =
    O_n
    +
    \lambda_{\mathrm{mem}}
    \left(
    \alpha_{\mathrm{mem}} \odot O_{\mathrm{mem}}
    \right),
\label{eq:memory_residual_injection}
\end{equation}
where the subscript $\mathrm{mem}$ refers to the Ray-Aligned Memory branch. Specifically, $O_{\mathrm{mem}}$ denotes the retrieved memory feature, $\lambda_{\mathrm{mem}}$ controls its global residual strength, and $\alpha_{\mathrm{mem}}$ is the per-token memory weight that suppresses unreliable retrievals.
Concatenating the unchanged clean-branch output $O_c$ from Eq.~\ref{eq:masked_attention_split} with the gated noisy-branch output $O_n^{\prime}$ from Eq.~\ref{eq:memory_residual_injection} yields the output of the \method{}-augmented masked self-attention:
\begin{equation}
    O^{\prime}
    =
    [O_c, O_n^{\prime}].
\label{eq:memory_augmented_attention_output}
\end{equation}
When CRG-RoPE also transforms values, self-attention and memory outputs are fused in ray-aligned space, then mapped back by $\phi^{-1}_{\ell}$ before output projection.


\section{Experiments}
\label{sec:experiments}

\begin{table*}[!t]
    \centering
    \caption{\textbf{Position encoding comparison on ViewBench.} We report visual quality (PSNR$\uparrow$, SSIM$\uparrow$, LPIPS$\downarrow$) and geometric consistency (LCE$\downarrow$) for 30\textdegree\ and 75\textdegree\ view synthesis. Column-wise best and second-best values are \textbf{bold} and \underline{underlined}.}
    \label{tab:main_results}
    \begin{tabular}{c|c c c c|c c c c}
        \toprule
        \multirow{2}{*}{\textbf{Method}} & \multicolumn{4}{c|}{\textbf{30 deg}} & \multicolumn{4}{c}{\textbf{75 deg}} \\
    & {PSNR $\uparrow$} & {SSIM $\uparrow$} & {LPIPS $\downarrow$} & {LCE $\downarrow$} & {PSNR $\uparrow$} & {SSIM $\uparrow$} & {LPIPS $\downarrow$} & {LCE $\downarrow$} \\
    \midrule
      3D RoPE    &17.09 &0.4133 &0.4219 &0.4929 &14.78 &0.3634 &0.5501 &0.4831 \\
      GTA        &17.33 &0.4325 &0.4165 &0.4707 &15.12 &0.3784 &0.5403 &0.4723 \\
      ViewRoPE   &17.53 &0.4378 &0.4080 &\underline{0.4497} &15.27 &\underline{0.3916} &0.5398 & 0.4562 \\
      RayRoPE    &\underline{17.98} &\underline{0.4550} &\underline{0.3929} &0.4583 &\underline{15.63} &0.3913 &\underline{0.5293} &\underline{0.4523}\\
      \method{} (Ours) &\textbf{18.16} &\textbf{0.4706} &\textbf{0.3886} &\textbf{0.4479}                            &\textbf{16.02} & \textbf{0.4176} &\textbf{0.5283} &\textbf{0.4416} \\
      \hline
     \end{tabular}
\end{table*}

\begin{figure*}[t!]
    \centering
    \includegraphics[width=0.975\textwidth]{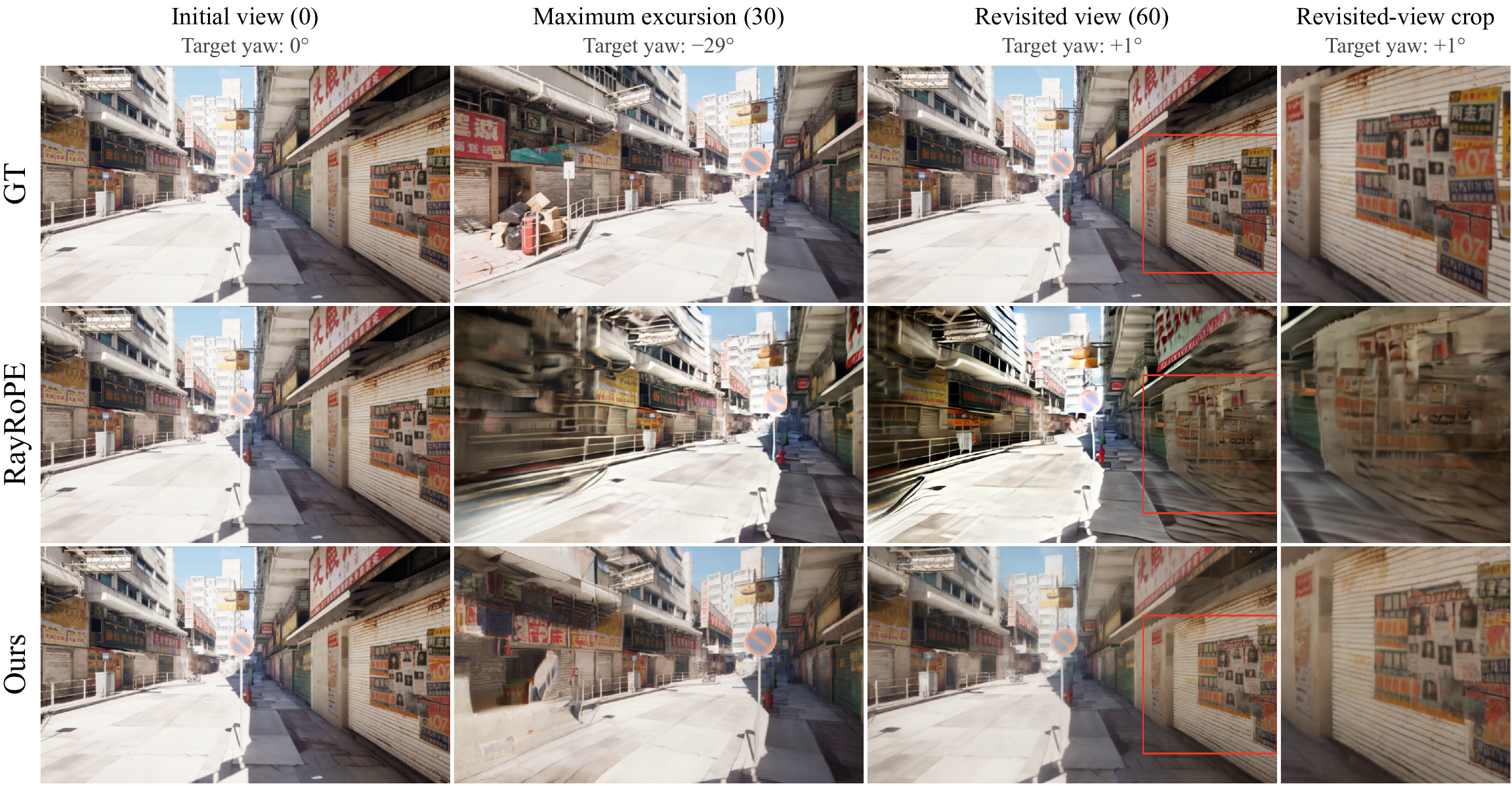}
    \caption{\textbf{Qualitative loop-closure comparison on ViewBench under a $30^\circ$ camera excursion.} 
    The initial view provides the appearance reference before camera motion; the maximum-displacement view verifies a large viewpoint change; the revisited view evaluates recovery after returning to the starting pose; and its crop highlights local structural and appearance drift.}
    \label{fig:memoryrope_qualitative}
\end{figure*}

\textbf{Datasets and Benchmarks.}
We evaluate \method{} on ViewBench~\citep{xiang2026viewrope} and RealEstate10K~\citep{re10K2018}. ViewBench provides camera poses and loop-closure trajectories across ten photorealistic UE5 environments, enabling evaluation of reconstruction quality and appearance consistency at revisited viewpoints. RealEstate10K provides real-world video sequences with estimated camera poses.

\noindent
\textbf{Metrics.}
We evaluate reconstruction quality using PSNR ($\uparrow$), SSIM ($\uparrow$), and LPIPS ($\downarrow$). For ViewBench only, we measure loop-closure error (LCE) between the generated return frame $\hat{\mathbf{x}}_T$ and the GT initial frame $\mathbf{x}_0$. Short-range evaluation uses PSNR, LPIPS, CLIP similarity, and DINOv2 similarity.

\noindent
\textbf{Experimental Setup.} 
For each dataset, controlled variants share a base checkpoint and are fine-tuned on eight NVIDIA A800 GPUs with one sample per GPU.
Training runs for 6,000 iterations on ViewBench and 4,000 on RealEstate10K.
At transformer layers 15 and 23, \method{} retrieves features from the initial anchor and up to two recent frames, using ungated residuals with a fixed weight of 0.25.
By default, retrieval is enabled during teacher-forced training and disabled during autoregressive inference.
ViewBench evaluation covers $30^\circ$ and $75^\circ$ trajectories with 140 samples per angle.
On RealEstate10K, we generate 49-frame videos conditioned on the first frame and camera trajectory, using identical test samples and sampling settings across controlled variants.

\begin{figure*}[!t]
    \centering
    \includegraphics[width=0.995\textwidth]{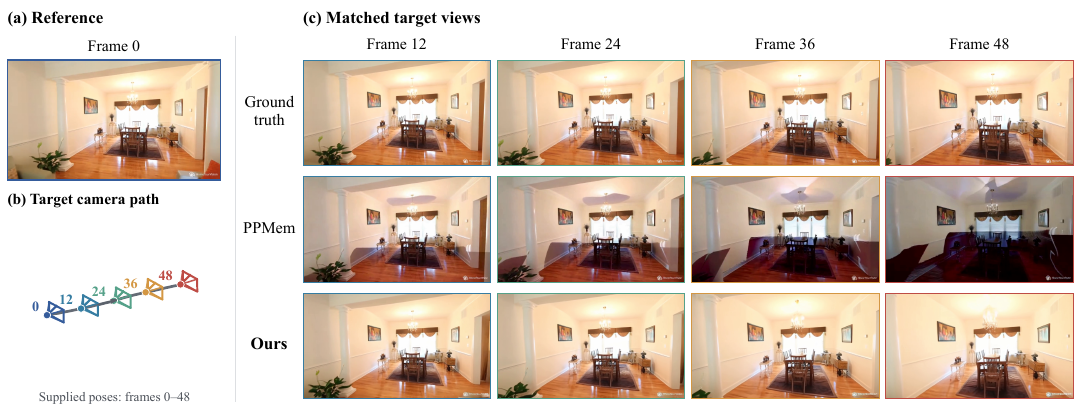}
    \caption{\textbf{Qualitative on RealEstate10K.} (a) Shared reference image. (b) Target camera trajectory, with colors matching the sampled views in (c). (c) Ground truth, PPMem, and Ours at corresponding frames.}
    \label{fig:re10k-camera-memory-on}
\end{figure*}

\subsection{Comparison with State-of-the-Art Methods}
\label{subsec:main}

\textbf{ViewBench.} 
Table~\ref{tab:main_results} shows the quantitative results. We compare \method{} with four positional encoding baselines on view synthesis at 30\textdegree\ and 75\textdegree, evaluating both visual quality and geometric consistency. \method{} achieves the best performance across all eight reported metrics, with improvements at both viewing angles. Compared with RayRoPE, the strongest baseline in PSNR and LPIPS, \method{} improves PSNR by 0.18\,dB at 30\textdegree\ and 0.39\,dB at 75\textdegree. The larger gain at 75\textdegree\ is accompanied by an SSIM increase from 0.3913 to 0.4176 and an LCE reduction from 0.4523 to 0.4416, suggesting that its benefits extend to more challenging viewpoint changes. 
Higher PSNR and SSIM indicate improved reconstruction fidelity and structural preservation, while lower LPIPS reflects closer perceptual agreement with the reference views. The accompanying reduction in LCE further indicates improved geometric consistency. These results support the effectiveness of \method{} in improving visual fidelity and geometric consistency across both evaluation settings.
Figure~\ref{fig:memoryrope_qualitative} shows qualitative comparisons: at the $70^\circ$ pitch target, \method{} places the building tops and trees closer to their ground-truth positions than RayRoPE, which retains a viewpoint nearer the initial frame. At the revisited view, both methods recover the scene layout, although \method{} remains visibly softer than the ground truth.

\begin{table}[t!]
\centering
\small
\setlength{\tabcolsep}{1.5pt}
\renewcommand{\arraystretch}{1.05}
\setlength{\belowcaptionskip}{4pt}
  \caption{\textbf{Camera-controlled methods on RealEstate10K.} 
  We evaluate on 100 scenes, conditioning on the first frame and scoring the remaining 48 frames. $^\dagger$ denotes results obtained using our selected subset of 100 clips. Column-wise best and second-best values are \textbf{bold} and \underline{underlined}.}
      \label{tab:re10k_100}
      \begin{tabular}{lcccc}
        \toprule
        \textbf{Method}
        & {PSNR $\uparrow$}
        & {LPIPS $\downarrow$}
        & CLIP $\uparrow$
        & DINOv2 $\uparrow$ \\
        \midrule
        VMem\citep{Li2025VMem}             &11.69 &0.626 &0.812 &0.547  \\
        SPMem\citep{wu2026spmem}            &18.42 &0.279 &0.920 &0.902 \\
        PPMem\citep{he2026ppmem}           &\textbf{22.46} &\textbf{0.168} &\textbf{0.965} &\underline{0.949} \\
        PPMem$^\dagger$\citep{he2026ppmem}  &16.87 &0.269 &0.952 &0.922 \\
        \method{}$^\dagger$(Ours) &\underline{19.51} &\underline{0.252} &\underline{0.962} &\textbf{0.951} \\
          \bottomrule
      \end{tabular}
\end{table}

\noindent
\paragraph{RealEstate10K.} 
Table~\ref{tab:re10k_100} presents a quantitative comparison of camera-controlled video generation methods on RealEstate10K.
On the shared 100-clip subset, \method{} outperforms PPMem$^\dagger$~\citep{he2026ppmem} across all four reported metrics, improving PSNR by 2.64\,dB and reducing LPIPS from 0.269 to 0.252.
Meanwhile, CLIP and DINOv2 similarities increase from 0.952 to 0.962 and from 0.922 to 0.951, respectively.
These improvements suggest that \method{} better preserves both low-level visual details and high-level semantic information under real-world camera motion.
Table~\ref{tab:re10k_results} further evaluates video quality,
camera trajectory accuracy, and visual fidelity on RealEstate10K.
\method{} achieves an FVD of 237.08, compared with 253.27 for TrajectoryCrafter~\citep{yu2025trajectorycrafter} and 299.33 for ReCamMaster~\citep{bai2025recammaster}.
Meanwhile, WorldForge~\citep{song2025worldforge} reports a lower FVD of 158.47, indicating room for further improvement in video generation quality.
The reported trajectory errors provide additional insight into camera controllability, although differences in trajectory normalization and evaluation protocols limit direct comparisons across methods.

Figure~\ref{fig:re10k-camera-memory-on} compares \method{} and PPMem on RealEstate10K using the same reference image and target camera trajectory.
Both methods capture the forward camera motion as the dining area gradually comes into closer view.
However, PPMem~\citep{he2026ppmem} introduces pronounced shadows on the ceiling and walls, progressively darkening the scene in a manner inconsistent with the ground truth.
In contrast, \method{} better preserves the room's illumination, wall colors, and furniture layout across viewpoints.
The differences become particularly evident at frames 36 and 48, where PPMem~\citep{he2026ppmem} exhibits substantial brightness drift across large regions of the scene.
Despite slight overexposure around the chandelier, \method{} maintains a more consistent overall appearance throughout the sequence.
Across all 48 target frames, \method{} achieves a PSNR of 20.00 and an LPIPS of 0.185, compared with 15.55 and 0.271 for PPMem~\citep{he2026ppmem}, respectively.
These results show the potential of ray-aware historical retrieval to preserve scene appearance under continuous camera motion.

\begin{table*}[t]
\centering
  \caption{\textbf{Camera-controlled methods on RealEstate10K.} 
  We evaluate on 200 scenes, conditioning on the first frame and scoring the remaining 48 frames.
  Evaluation covers video quality (FVD), camera trajectory accuracy (ATE/RRE/RTE), and reference-based visual fidelity (LPIPS/SSIM). Column-wise best and second-best values are \textbf{bold} and \underline{underlined}, ranked by mean.}
      \label{tab:re10k_results}
      \begin{tabular}{lcccccc}
        \toprule
        \textbf{Method}
        & \textbf{FVD $\downarrow$}
        & \textbf{ATE $\downarrow$}
        & \textbf{RRE $\downarrow$}
        & \textbf{RTE $\downarrow$}
        & \textbf{LPIPS $\downarrow$}
        & \textbf{SSIM $\uparrow$} \\
        \midrule
        WorldForge           &\textbf{158.47} &5.8838 &0.4373 &1.4176 & $\underline{0.42} \pm 0.20$ & $0.56 \pm 0.17$ \\
        Trajectory Attention &616.81 &18.060 &0.8492 &3.2817 & $0.45 \pm 0.20$ & $\mathbf{0.64} \pm 0.16$ \\
        TrajectoryCrafter    &253.27 &\underline{4.1568} &\underline{0.4235} &\underline{0.9794} & $0.43 \pm 0.17$ & $\underline{0.63} \pm 0.16$ \\
        ReCamMaster          &299.33 &5.1924 &0.4627 &1.6436 & $0.59 \pm 0.15$ & $0.53 \pm 0.15$ \\
        \method{} (Ours)    &\underline{237.08} &\textbf{3.2530} &\textbf{0.4221} &\textbf{0.9162} & $\mathbf{0.41} \pm 0.17$ & 0.532 $\pm 0.18$ \\
          \bottomrule
      \end{tabular}
\end{table*}

\begin{table}[tp]
    \centering
    \caption{\textbf{Component ablation on ViewBench at $75^\circ$.} All variants use the same ViewBench training schedule, anchor--recent set, and evaluation protocol. CRG means Camera-Ray Geometry. Column-wise best and second-best values are \textbf{bold} and \underline{underlined}.}
    \small
     \setlength{\tabcolsep}{3pt}
    \label{tab:ablComponent}
    \begin{tabular}{lcccc}
        \toprule
        \textbf{Method} & \textbf{PSNR $\uparrow$} & \textbf{SSIM $\uparrow$} & \textbf{LPIPS $\downarrow$} & \textbf{LCE $\downarrow$} \\
        \midrule
         w/o CRG-RoPE            & 15.18    &0.4021   &0.5310   &0.4514 \\
         w/o Ray-Aligned Memory  & \underline{15.80} &\underline{0.4139} &\underline{0.5291} &\underline{0.4493} \\
         \method{}              & \textbf{16.02} &\textbf{0.4176} &\textbf{0.5283} &\textbf{0.4416} \\
        \bottomrule
    \end{tabular}
\end{table}

\subsection{Analysis and Ablation Studies}

\paragraph{Component ablation.}
Table~\ref{tab:ablComponent} investigates the individual contributions of CRG-RoPE and Ray-Aligned Memory under the challenging $75^\circ$ camera motion setting. Removing CRG-RoPE decreases PSNR from 16.02 to 15.18\,dB and SSIM from 0.4176 to 0.4021, while increasing both LPIPS and LCE. This degradation suggests that camera-ray geometry facilitates cross-view feature alignment, particularly under substantial viewpoint changes where image-plane proximity becomes an unreliable cue for spatial correspondence. Removing Ray-Aligned Memory reduces PSNR by 0.22\,dB and increases LCE from 0.4416 to 0.4493. Although the causal backbone already attends to historical frames, independently normalized memory retrieval lets noisy queries aggregate historical appearance features without competition from current-frame tokens. These results suggest that camera-ray geometry and explicit historical retrieval play complementary roles in improving reconstruction fidelity and loop-closure consistency.

\paragraph{Memory-source ablation.}
Table~\ref{tab:memory_source_ablation} shows that our Anchor + Recent strategy achieves the best results across all reported metrics at both $30^\circ$ and $75^\circ$.
Extending recent history from two to three frames improves LPIPS and LCE but slightly reduces PSNR at both rotation angles.
Under the same three-frame memory budget, our strategy outperforms Recent 3 by 0.28\,dB and 0.17\,dB in PSNR and reduces LPIPS by 0.0130 and 0.0064 at $30^\circ$ and $75^\circ$, respectively.
The corresponding LCE decreases from 0.4592 to 0.4473 and from 0.4502 to 0.4413.
Consecutive recent frames often contain redundant visual information due to their temporal and spatial proximity. By retaining the initial anchor, our strategy preserves appearance cues from previously observed regions that may gradually disappear from the recent temporal window, while recent frames maintain local temporal continuity.
These results demonstrate the effectiveness of combining long-range appearance references with short-range temporal context under a fixed memory budget.

\begin{table}[t!]
    \centering
        \caption{\textbf{Memory-source ablation on ViewBench.} During training, memory for frame $t$ draws from $\{t-2,t-1\}$ (Recent 2), $\{t-3,t-2,t-1\}$ (Recent 3), or $\{0,t-2,t-1\}$ (Anchor + Recent), retaining only distinct preceding frames.
        LCE is loop-closure LPIPS. Column-wise best and second-best values are \textbf{bold} and \underline{underlined}.}\label{tab:memory_source_ablation}
	\small
    \setlength{\tabcolsep}{2.1pt}
    \begin{tabular}{c|>{\footnotesize}c >{\footnotesize}c >{\footnotesize}c|>{\footnotesize}c >{\footnotesize}c >{\footnotesize}c}
    \toprule
    \multirow{2}{*}{\textbf{Method}} & \multicolumn{3}{c|}{\textbf{30 deg}} & \multicolumn{3}{c}{\textbf{75 deg}} \\
    & \textbf{PSNR $\uparrow$}  & \textbf{LPIPS $\downarrow$} & \textbf{LCE $\downarrow$} & \textbf{PSNR $\uparrow$}  &\textbf{LPIPS $\downarrow$} & \textbf{LCE $\downarrow$} \\
		\midrule
        Recent 2       &\underline{18.20} &0.4027 &0.4621 &\underline{15.82} &0.5337 &0.4718\\
        Recent 3       &18.17 &\underline{0.4001} &\underline{0.4592} &15.76 &\underline{0.5317} &\underline{0.4502}\\
		Anchor+Recent &\textbf{18.45} &\textbf{0.3871} &\textbf{0.4473} &\textbf{15.93} &\textbf{0.5253} &\textbf{0.4413}\\
		\bottomrule
	\end{tabular}
\end{table}

\section{ Discussion and Conclusion}
\label{sec:conclusion}
We presented \method{}, a ray-aware historical retrieval framework for view-consistent camera-controlled video generation. By integrating camera-ray rotary encoding with independently normalized memory attention, \method{} enables noisy-frame queries to explicitly retrieve appearance information from clean historical features during teacher-forced training.
The proposed anchor-and-recent memory design combines long-range appearance references with short-range temporal context under a bounded memory budget.
Experiments on ViewBench demonstrate improvements in reconstruction quality and loop-closure consistency, even with auxiliary memory retrieval disabled during autoregressive inference. Ablations highlight the importance of frame selection for cross-view consistency. Experiments on RealEstate10K reveal trade-offs between reconstruction fidelity, video quality, and camera trajectory accuracy under real-world camera motion.
Future work will explore adaptive memory selection and retrieval strategies to further improve long-term scene consistency and camera controllability.


{
    \small
    \bibliographystyle{ieeenat_fullname}
    \bibliography{main}
}



\clearpage
\appendix
\setcounter{page}{1}
\maketitlesupplementary


\section{MemoryRoPE Details}
\subsection{MemoryRoPE Training and Inference}
\label{sec:supp_memoryrope_algorithms}
During teacher-forced flow matching, MemoryRoPE uses Ray-Aligned Memory to
read from clean historical frames with a separate attention normalization.
The historical fixed-depth ViewBench protocol uses Camera-Ray Geometry RoPE
(CRG-RoPE) with $d_0=1$. Auxiliary inference retrieval is OFF by default in
this protocol. We evaluate pose-adaptive retrieval separately on the same
checkpoint. 

\subsection{Teacher-Forced Flow Matching}

A frozen VAE encodes each video into $Z_0$ with $T$ latent frames;
spatial patchification yields $N$ tokens per frame. All indices refer to latent frames
($T=16$ for a 61-frame video). We sample Gaussian noise $\epsilon$ and one
scheduler index $s$ per video, obtaining a noise coefficient $\sigma_s$
shared across frames and a conditioning timestep $\tau_s$:
\begin{equation}
    Z_{\sigma_s}=(1-\sigma_s)Z_0+\sigma_s\epsilon,
    \qquad U^\star=\epsilon-Z_0.
\label{eq:supp_memoryrope_flow}
\end{equation}
The clean and noisy latents are concatenated along time,
\begin{equation}
    Z_{\mathrm{in}}=[Z_0;Z_{\sigma_s}],
    \qquad \boldsymbol{\tau}=[\mathbf 0;\tau_s\mathbf 1],
\label{eq:supp_memoryrope_concat}
\end{equation}
with duplicated, frame-aligned text conditions. Subscripts $c$ and $n$
denote clean and noisy branches.

For query frame $f$ and key frame $j$, the frame-level attention mask is
\begin{equation}
\begin{aligned}
    A_{cf,cj}&=\mathbf 1[j\leq f],&
    A_{cf,nj}&=0,\\
    A_{nf,cj}&=\mathbf 1[j<f],&
    A_{nf,nj}&=\mathbf 1[j=f].
\end{aligned}
\label{eq:supp_memoryrope_tf_mask}
\end{equation}
All spatial tokens in an allowed frame pair are visible. A noisy frame
thus reads only earlier clean frames and its own noisy tokens. The causal
clean branch prevents current or future targets from entering this context.

Only noisy predictions $\widehat U_n$ are supervised:
\begin{equation}
    \mathcal L_{\mathrm{FM}}
    =\mathbb E\!\left[
      \frac{\|\widehat U_n-U^\star\|_F^2}{2D_z}
      \right],
    \qquad D_z=|Z_0|.
\label{eq:supp_memoryrope_loss}
\end{equation}
Here $D_z$ counts latent tensor elements. The factor $2$ matches the
implemented mean over the masked clean/noisy tensor.
Historical keys and values remain differentiable; no auxiliary memory or
correspondence loss is used. Algorithm~\ref{alg:supp_memoryrope_train}
summarizes one training update.

\begin{algorithm}[t]
\caption{MemoryRoPE teacher-forced flow matching (one update)}
\label{alg:supp_memoryrope_train}
\begin{algorithmic}[1]
\REQUIRE Video $I$, text, cameras $\mathcal C$; trainable parameters $\theta$
\STATE Encode $Z_0$ with the frozen VAE
\STATE Sample $s,\epsilon$; construct noisy latents and flow targets
using Eq.~\eqref{eq:supp_memoryrope_flow}
\STATE Form paired inputs and timesteps using
Eq.~\eqref{eq:supp_memoryrope_concat}; duplicate frame conditions
\FOR{each transformer block $\ell$}
    \STATE Compute $Q,K,V$; apply spatiotemporal RoPE and
    fixed-depth CRG-RoPE ($d_0=1$)
    \STATE Compute $[O_c;O_n]$ with the causal mask in
    Eq.~\eqref{eq:supp_memoryrope_tf_mask}
    \IF{$\ell\in\{15,23\}$}
        \STATE Read anchor-and-recent history for each noisy frame
        using Eqs.~\eqref{eq:supp_memoryrope_selection}--\eqref{eq:supp_memoryrope_read}
        \STATE Add the memory residual to $O_n$ only
        (Eq.~\eqref{eq:supp_memoryrope_residual}, $\lambda_{\mathrm{mem}}=0.25$)
    \ENDIF
    \STATE Apply the ray output transform, output projection,
    and remaining block operations
\ENDFOR
\STATE Predict $\widehat U_n$; update $\theta$ using
$\mathcal L_{\mathrm{FM}}$ in Eq.~\eqref{eq:supp_memoryrope_loss}
\end{algorithmic}
\end{algorithm}

\subsection{Ray-Aligned Memory with Fixed-Depth CRG-RoPE}

Spatiotemporal-Ray Rotary Encoding has two stages. Spatiotemporal RoPE first
rotates $Q_b,K_b$ at the same video-grid coordinates in both branches and
leaves $V_b$ unchanged. Fixed-depth CRG-RoPE (\texttt{wan\_adapter}) then
transforms the selected feature channels at layer $\ell$,
\begin{equation}
\begin{split}
    &(\widetilde Q_b,\widetilde K_b,\widetilde V_b,\phi_{\ell,b}^{-1})\\
    &\quad=\mathcal R_{\mathrm{CRG}}^\ell
      (Q_b^{\mathrm{ST}},K_b^{\mathrm{ST}},V_b;
       \mathcal C,d_0),\quad d_0=1,
\end{split}
\label{eq:supp_memoryrope_geometry}
\end{equation}
where $\mathcal C$ denotes camera parameters and $\phi_{\ell,b}^{-1}$ is the
inverse output transform. The encoding uses a fixed depth,
not predicted scene depth or learned depth uncertainty.

For noisy frame $f$, we select an anchor-and-recent set,
\begin{equation}
\begin{aligned}
    \mathcal M_f
    &=\{a\in\mathcal A:0\leq a<f\}\\
    &\quad\cup\{j:\max(0,f-r)\leq j<f\}.
\end{aligned}
\label{eq:supp_memoryrope_selection}
\end{equation}
The Anchor + Recent 2 policy uses $\mathcal A=\{0\}$ and $r=2$, yielding
at most three distinct historical frames. The anchor provides a long-range appearance reference,
while recent frames provide local context. Selection is temporal; geometry
conditions token matching within the selected frames.

For each attention head, the memory read is
\begin{equation}
    O_f^{\mathrm{mem}}
    =\operatorname{softmax}\!\left(
      \frac{\widetilde Q_{n,f}
      \widetilde K_{c,\mathcal M_f}^{\top}}{\sqrt{d_h}}
      \right)\widetilde V_{c,\mathcal M_f},
\label{eq:supp_memoryrope_read}
\end{equation}
where $d_h$ is the head dimension and $O_f^{\mathrm{mem}}=0$ for empty
history. This read reuses the backbone projections but normalizes over
selected clean tokens independently of the original self-attention.
Given the backbone attention output $[O_c;O_n]$, we update
\begin{equation}
    O'_{n,f}=O_{n,f}+\lambda_{\mathrm{mem}}O_f^{\mathrm{mem}},
    \qquad O'_c=O_c.
\label{eq:supp_memoryrope_residual}
\end{equation}
The fused outputs pass through $\phi_{\ell,b}^{-1}$ and the original output
projection. The fixed-depth configuration uses $\lambda_{\mathrm{mem}}=0.25$
at zero-based layers $\{15,23\}$ without a learned gate. Gated ablations
apply the token-wise memory gate $\alpha_{\mathrm{mem}}$ from the main paper
before adding the residual.

\subsection{Causal Inference}

With auxiliary inference retrieval OFF, sampling uses the trained backbone,
fixed-depth CRG-RoPE, and the standard causal KV cache. Algorithm~\ref{alg:supp_memoryrope_inference} summarizes sampling.

A zero-timestep causal pass over the source latents initializes each layer's
cache. For each target frame, denoising attends to all committed history
and the current noisy tokens, using the frame's global index for
spatiotemporal RoPE. Conditional and null-text branches share the committed
cache, which remains unchanged throughout denoising. After sampling, one
conditional forward pass at zero timestep recomputes and appends the
finalized frame's keys and values exactly once. Memory layers additionally read
\begin{equation}
    \widehat O_{t,s}^{\mathrm{mem}}
    =\operatorname{Attn}\!\left(
      \widetilde Q_{t,s},
      \widetilde K_{\mathcal M_t}^{\mathrm{cache}},
      \widetilde V_{\mathcal M_t}^{\mathrm{cache}}
      \right),
\label{eq:supp_memoryrope_infer_read}
\end{equation}
and apply the residual fusion in Eq.~\eqref{eq:supp_memoryrope_residual}.
This read is active only during denoising, not source prefill or cache
commit. Unlike training history, cached frames after the source prefix
are model-generated. The bounded selection limits the explicit read,
not the backbone's growing KV-cache storage.

\begin{algorithm}[t]
\caption{MemoryRoPE causal inference}
\label{alg:supp_memoryrope_inference}
\begin{algorithmic}[1]
\REQUIRE Source, text, cameras, sampler; retrieval flag
$m\in\{0,1\}$ ($m=0$ for retrieval OFF)
\STATE Encode source; prefill causal KV caches at zero timestep
without retrieval
\FOR{each target latent frame $t$}
    \STATE Initialize $Z_t$ from Gaussian noise
    \FOR{each sampling step}
        \STATE Predict conditional and null-text flows, adding
        the memory residual at selected layers only if $m=1$
        \STATE Apply classifier-free guidance and update $Z_t$;
        keep caches unchanged
    \ENDFOR
    \STATE Commit finalized $Z_t$ once via a conditional
    zero-timestep pass without retrieval
\ENDFOR
\STATE Clear caches and VAE-decode source and generated latents
\RETURN Generated video
\end{algorithmic}
\end{algorithm}

\paragraph{Training--inference discrepancy.}
In the fixed-depth ViewBench setting with auxiliary inference retrieval OFF,
the backbone uses the memory residual during training and omits it during sampling. This computational mismatch is distinct from the shift from
clean training history to model-generated inference history.

\section{Further Qualitative Results}
\label{sec:supp_qualitative}

\begin{figure*}[!t]
    \centering
    \includegraphics[width=\textwidth]{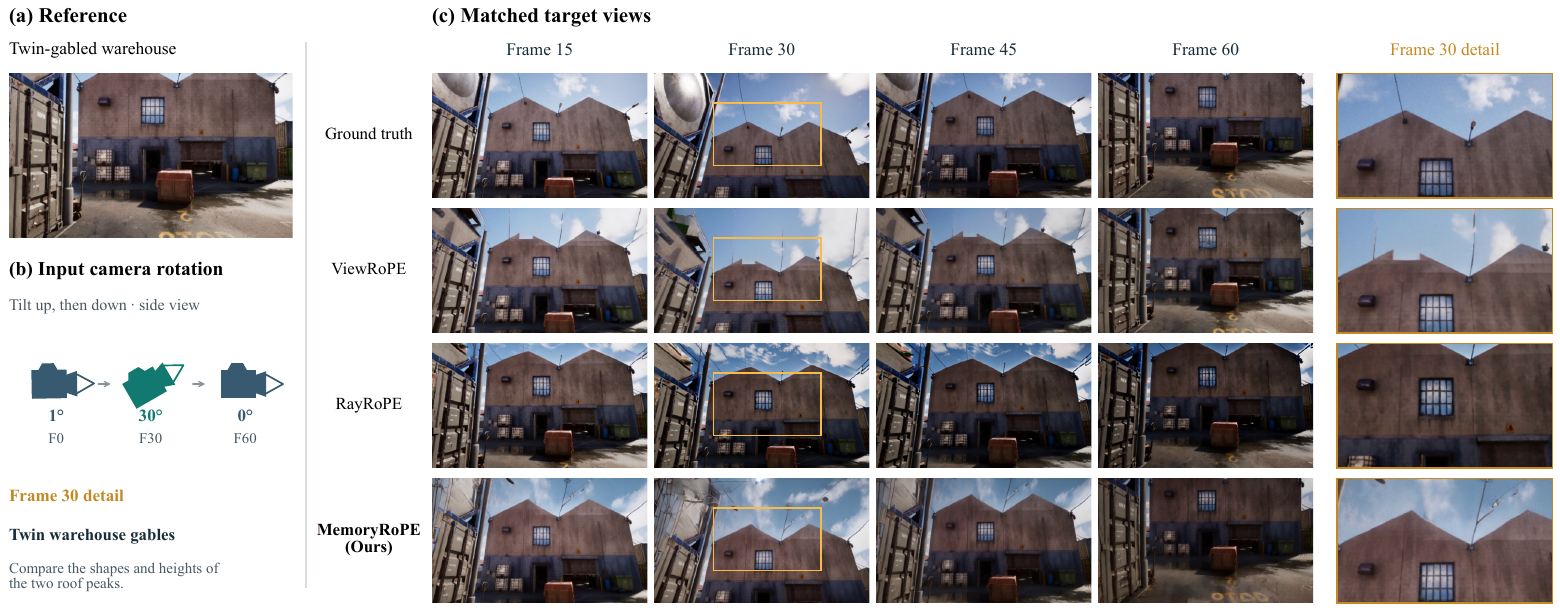}
    \par\smallskip
    \includegraphics[width=\textwidth]{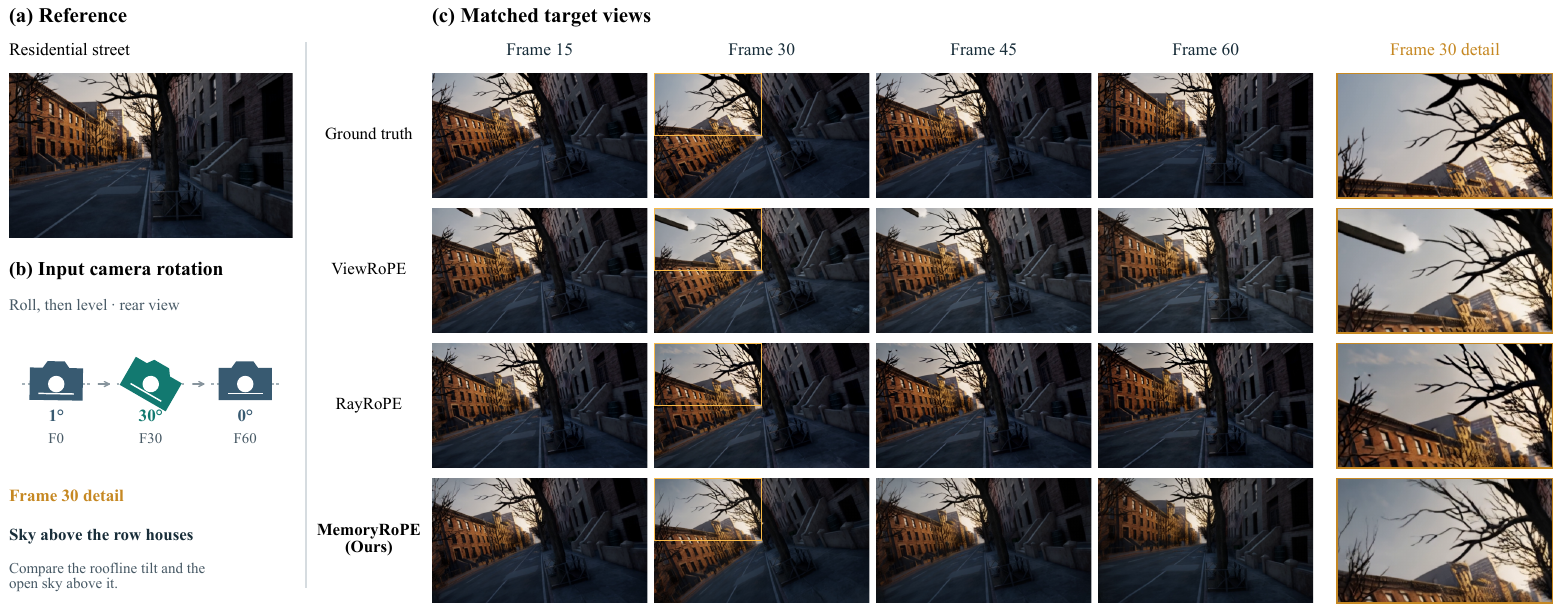}
    \caption{\textbf{Pitch and roll on historical ViewBench sequences.}
    The warehouse sequence (top) uses a pitch command and the residential
    street (bottom) uses a roll command. The camera icons show the input
    orientations at frames 0, 30, and 60. The rightmost column enlarges the
    same frame~30 region across the ground truth and all three methods.}
    \label{fig:supp_viewbench_pitch_roll}
\end{figure*}

\paragraph{Qualitative results on  ViewBench.}
Figure~\ref{fig:supp_viewbench_pitch_roll} compares two historical ViewBench sequences at nominal $30^\circ$. We ranked 120 single-axis clips by MemoryRoPE's target-frame LPIPS relative to both baselines and selected these examples after inspecting the frames. The MemoryRoPE checkpoint shown here uses an ungated memory residual with scale $1.0$ .

\textit{Pitch.} At frame~30, the upward tilt reveals two triangular warehouse
gables. ViewRoPE flattens the left peak, while RayRoPE places the facade
high enough that both peaks fall above the common crop. MemoryRoPE preserves
both peaks and the V-shaped notch above the window, although the overhead
wires differ from the target.

\textit{Roll.} In the street scene, the target roofline runs near the lower
edge of the frame~30 crop, leaving open sky above the houses. ViewRoPE
introduces a dark bar across the upper-left sky. RayRoPE places the left
roofline higher in the crop and gives it a steeper slope. MemoryRoPE more
closely matches the roofline and the extent of visible sky, although the
fine branches still differ.

\begin{figure*}[!t]
    \centering
    \includegraphics[width=\textwidth]{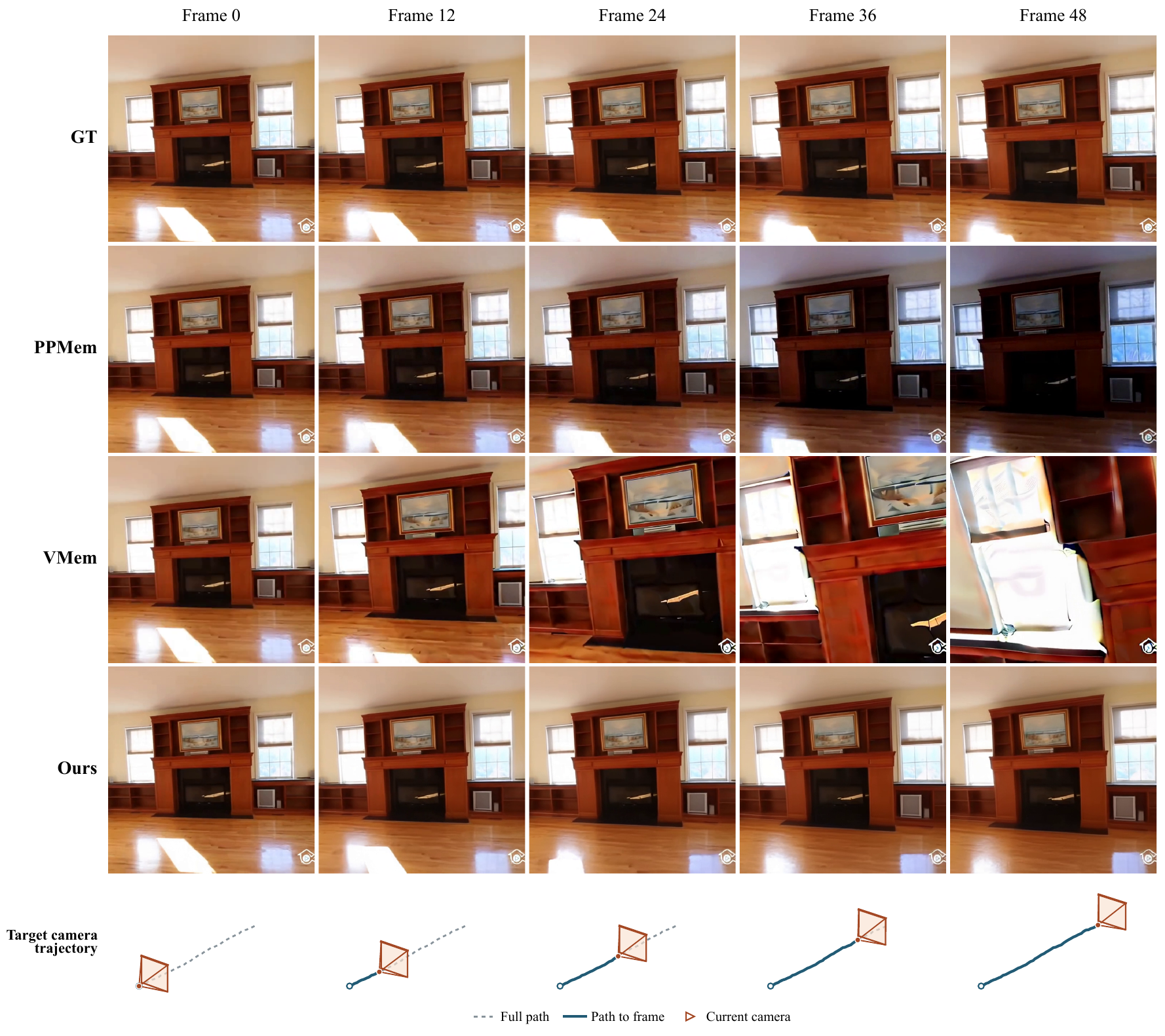}
    \par\smallskip
    \caption{{\textbf{Camera-controlled view synthesis on RealEstate10K.} As the camera approaches the fireplace, the mantel gradually fills more of the ground-truth view. Our prediction preserves the warm wood tones and keeps the painting and both flanking windows visible through frame~48. PPMem retains similar framing as the woodwork progressively darkens. VMem enlarges the mantel until the painting leaves the frame. The blue trace shows the prescribed camera path up to each displayed frame, and the orange frustum marks the target pose. All image panels show the same central square crop. VMem receives this crop as input, while PPMem and our method receive the wider reference image. We show the predictions with lower mean LPIPS over frames~1--48. Camera-scale calibration uses ground-truth frames~0, 16, 32, and~48. }} \label{fig:supp_re10}
\end{figure*}

\begin{figure*}[!t]
    \centering
    \includegraphics[width=\textwidth]{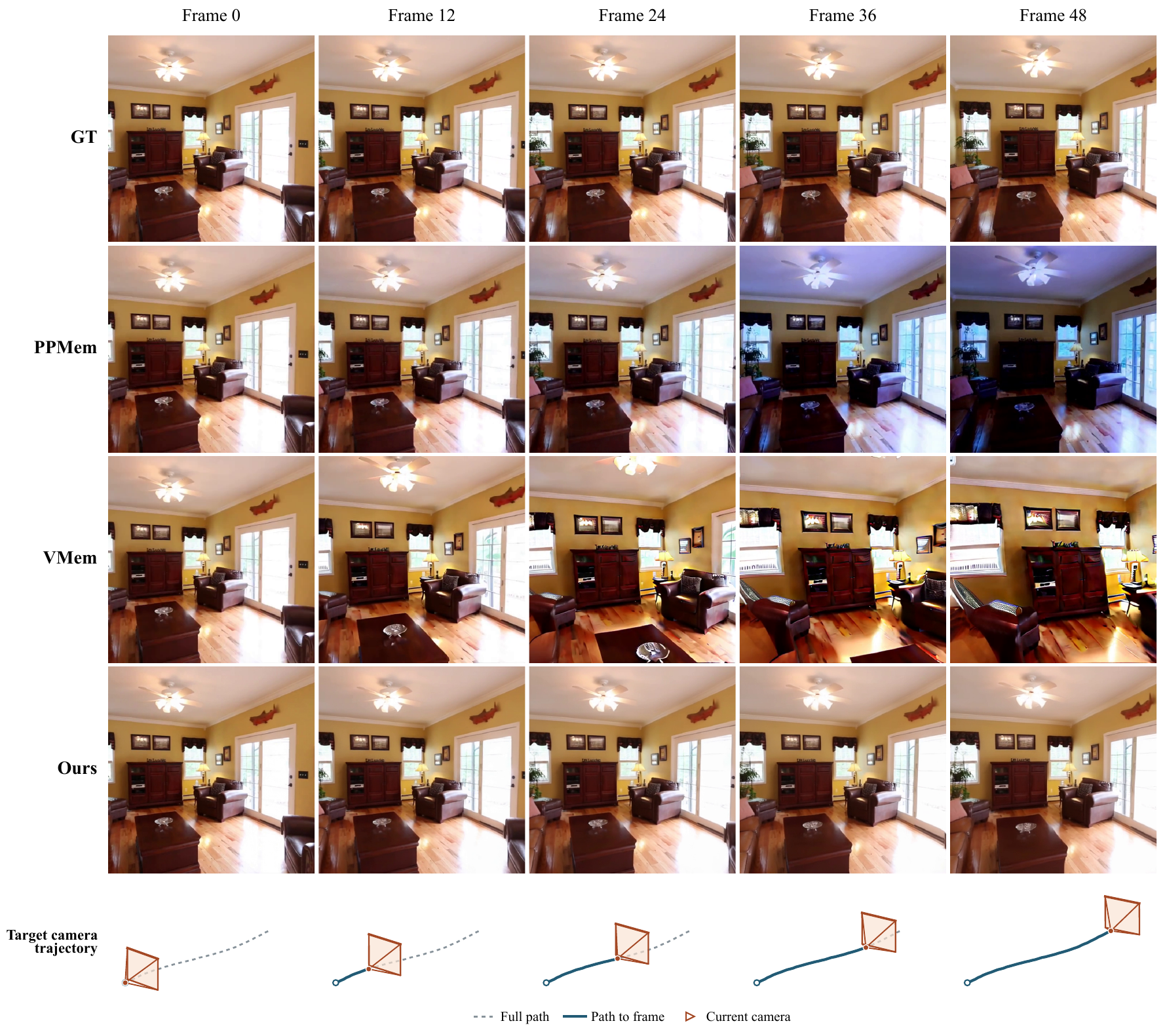}
    \caption{{\textbf{Camera-controlled view synthesis during a doorway turn on RealEstate10K. }As the camera advances and turns left, the foreground door shifts relative to the distant windows. Each column pairs the scene view with its target pose, shown by the orange frustum along the blue trajectory.}} \label{fig:supp_re101}
\end{figure*}

\paragraph{Qualitative results on RealEstate10K.}
In Fig.~\ref{fig:supp_re10}, our method preserves the mantel’s warm tones and keeps the painting and both windows in view as the camera advances, while PPMem darkens the room and VMem magnifies the mantel until the painting leaves the frame. Median endpoint error on 233 shared tracks is 6.90 px for PPMem and 15.33 px for ours.
The doorway turn in Fig.~\ref{fig:supp_re101} reveals a similar difference: our result follows the rightward shift of the foreground door relative to the distant windows, while VMem loses the door by frame~48. PPMem retains much of the layout in both clips, but its predictions darken noticeably at frames~36 and~48. Our results remain closer in brightness to the corresponding ground-truth views.

\end{document}